\documentclass[a4paper,twoside]{article}

\usepackage{epsfig}
\usepackage{calc}
\usepackage{amssymb}
\usepackage{amstext}
\usepackage{amsmath}
\usepackage{multicol}
\usepackage{pslatex}
\usepackage{apalike}
\usepackage{graphicx}
\usepackage{booktabs}
\usepackage{multirow}
\usepackage[table]{xcolor}
\usepackage{algorithm2e}
\usepackage[bottom]{footmisc}
\usepackage{xspace}
\usepackage{url}
\usepackage{SCITEPRESS}

\newcommand{\thetad}{\theta_{\mathrm{d}}}
\newcommand{\thetan}{\theta_{\mathrm{n}}}
\newcommand{\alphad}{\alpha_{\mathrm{d}}}
\newcommand{\alphan}{\alpha_{\mathrm{n}}}
\newcommand{\thetastatd}{\tilde{\theta}_{\mathrm{d}}}
\newcommand{\thetastatn}{\tilde{\theta}_{\mathrm{n}}}
\newcommand{\thetacap}{\theta_{\mathrm{cap}}}

\newcommand{\best}[1]{\cellcolor{red!25}#1}
\newcommand{\second}[1]{\cellcolor{orange!25}#1}

\makeatletter
\newcommand{\citenp}[1]{\nocite{#1}\@ifundefined{b@#1}{\textbf{?}}{\csname b@#1\endcsname}}
\makeatother
\begin{document}

\title{SelfFence: Training-Free, Self-Calibrated Filtering for Mesh Extraction from Gaussian Splatting}

\author{\authorname{Yukun Shi, Zhentao Huang and Minglun Gong}
\affiliation{University of Guelph, Guelph, Canada}
\email{\{yshi21, zhentao, minglun\}@uoguelph.ca}
}


\abstract{Gaussian Splatting (GS) surface-reconstruction methods such as PGSR, 2DGS, and RaDe-GS all extract their meshes the same way: TSDF fusion of rendered depth maps, with every pixel weighted uniformly. Unreliable pixels are usually handled with a single fixed angle threshold, switched on by hand per dataset, which does not transfer: the unreliable tail of each angle distribution shifts with view, backbone, and dataset. We propose \emph{SelfFence}, a training-free filter that replaces the fixed threshold with a per-image, self-calibrated rule. A pixel is dropped before TSDF integration if its depth-incidence or normal-consistency angle exceeds the median-plus-two-standard-deviations fence of that angle's per-image distribution. A geometric grazing-angle fallback takes over where the fence becomes unphysical. SelfFence is a drop-in replacement for the fixed-threshold check: it applies unchanged to any TSDF-based GS pipeline that renders per-pixel depth and normals, with no retraining and no per-dataset tuning. Applied with one fixed configuration to three architecturally distinct backbones on DTU and Tanks and Temples, it improves every backbone $\times$ dataset combination and nearly every scene. Fixed and global thresholds tuned on one combination regress at least one other. On each dataset, its best result surpasses every published method we compare. Code is available at \url{https://github.com/Ricky-S/SelfFence}.}

\onecolumn \maketitle \normalsize \setcounter{footnote}{0} \vfill

\section{\uppercase{Introduction}}
\label{sec:intro}

\begin{figure*}[t]
\centering
\includegraphics[width=\textwidth]{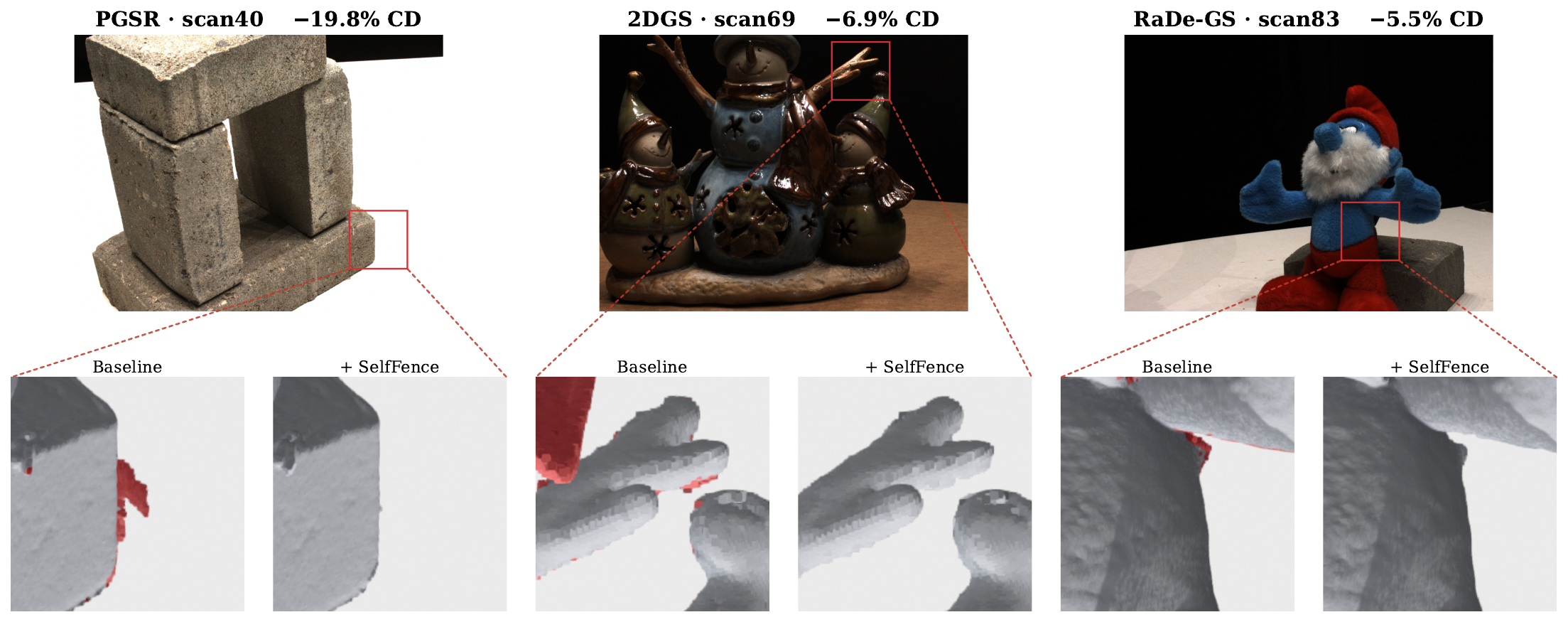}
\caption{SelfFence cleans local geometry across three Gaussian Splatting backbones with one fixed configuration. Top: reference views, with the zoomed region boxed in red. Bottom: the extracted meshes of the boxed region on PGSR scan40, 2DGS scan69, and RaDe-GS scan83: the baseline with SelfFence-removed vertices in red (left) and the filtered result (right).}
\label{fig:teaser}
\end{figure*}

3D surface reconstruction from multi-view images is a fundamental problem in computer vision, and downstream applications such as physics simulation, AR scene composition, and 3D content creation rely on accurate triangle meshes. Recent variants of 3D Gaussian Splatting (3DGS, \citenp{kerbl2023gaussian}) have driven rapid progress in surface reconstruction: PGSR~\cite{chen2024pgsr}, 2DGS~\cite{huang20242dgs}, and RaDe-GS~\cite{zhang2024rade} achieve high-quality geometry through surface-aligned representations or rasterized depth. Despite their different representations, all three extract the final mesh the same way: truncated signed distance function (TSDF) fusion~\cite{curless1996volumetric} of rendered depth maps, followed by Marching Cubes~\cite{lorensen1987marching}.

Comparatively little attention has gone to that final stage. The depth maps fed into TSDF fusion are integrated uniformly, or at most behind a single hand-set angle threshold. Two per-pixel cues are widely known to flag unreliable observations: the depth-incidence angle, where grazing incidence amplifies small depth errors, and the angle between the rendered and depth-derived normals, where large disagreement marks local geometric inconsistency near depth discontinuities, thin structures, and poorly optimized regions. Neither cue is new: the first is a classical multi-view stereo (MVS) reliability signal (COLMAP's incident-angle prior, \citenp{schoenberger2016mvs}), the second a training-time regularizer in surface-aligned Gaussian Splatting (GS) methods~\cite{huang20242dgs,chen2024pgsr}. Yet in the standard RGB-only rendered-depth pipeline, extraction applies at most one of them, behind a fixed threshold switched on by hand per dataset: PGSR~\cite{chen2024pgsr} enables an $80^\circ$ depth-angle filter on Tanks and Temples (T\&T) but not on DTU. The standard TSDF extraction shared by these methods never combines both cues, and never derives its thresholds from the data itself.

Instead of hand-setting the thresholds, we derive them from the renderer's own statistics. Our key observation is that the pixels that corrupt TSDF fusion live in the upper tail of each image's angle distributions, and that this tail moves across views, backbones, and datasets, so no single scalar sits in the right place everywhere. The best fixed thresholds we found on PGSR raise RaDe-GS's DTU error by $27.5\%$, while a purely data-derived fence silently degenerates into a near no-op on two of the three T\&T backbones (Tables~\ref{tab:ablation_delta} and~\ref{tab:transfer}). A reliable rule must therefore be \emph{self-calibrated}: each threshold is the median plus two standard deviations of that angle's per-image distribution, with a geometric grazing-angle fallback exactly where those statistics become unphysical.

The resulting filter, \emph{SelfFence}, drops a pixel before TSDF integration if its depth-incidence angle or its normal-consistency angle exceeds the corresponding per-image $\mathrm{median}+2\sigma$ fence. On the depth axis, an $80^\circ$ geometric bound replaces any fence that exceeds $90^\circ$, and surviving pixels are fused exactly as in the baseline pipeline. SelfFence is a drop-in replacement for the fixed-threshold check in TSDF-based GS mesh extraction: it applies unchanged to any such pipeline that renders per-pixel depth and normals, with no retraining and no per-dataset tuning. Applied with one fixed configuration to PGSR, 2DGS, and RaDe-GS on DTU~\cite{jensen2014dtu} and T\&T~\cite{knapitsch2017tanks}, SelfFence improves each backbone's official extraction on every backbone $\times$ dataset combination and on nearly every scene (Section~\ref{sec:main_results} and Figure~\ref{fig:teaser}). On DTU the filtered PGSR has a lower mean Chamfer Distance than every published method in our comparison, including more recent training-time systems such as QGS~\cite{zhang2025qgs} and GS-2M~\cite{nguyen2026gs2m}, and on T\&T the filtered RaDe-GS has a higher mean F-score than every published method in our comparison, including CoMe~\cite{radl2026come}.

To summarize, our contributions are:
\begin{enumerate}
\item We show that the unreliable tail of the per-image angle distributions moves across views, backbones, and datasets, so fixed and global thresholds tuned on one combination do not transfer: the best fixed pair falls below the baseline on three of the six combinations and a global fence on four.
\item We propose SelfFence, which replaces the hand-set threshold of GS mesh extraction with a per-image, self-calibrated fence (median $+\,2\sigma$) on two cues, depth incidence and the disagreement between rendered and depth-derived normals, with a geometric $80^\circ$ fallback only where the fence becomes unphysical.
\item With one fixed configuration and no retraining, SelfFence improves all six backbone $\times$ dataset combinations (three architecturally distinct backbones on two benchmarks) and 59 of 63 backbone-scene cases.
\end{enumerate}

\section{\uppercase{Related Work}}
\label{sec:related}

\subsection{Surface Reconstruction from Gaussian Splatting}
\label{sec:related_gs}

3D Gaussian Splatting~\cite{kerbl2023gaussian} represents scenes with explicit anisotropic 3D Gaussians for real-time rendering, but unconstrained primitives do not naturally form surfaces. Variants that improve surface quality address this in different ways. SuGaR~\cite{guedon2024sugar} regularizes Gaussians and extracts meshes via Poisson reconstruction~\cite{kazhdan2013screened}. 2DGS~\cite{huang20242dgs} replaces 3D Gaussians with 2D oriented surfels, trained with depth-distortion and normal-consistency regularization. PGSR~\cite{chen2024pgsr} uses planar-based primitives with unbiased depth rendering and multi-view photometric consistency. Gaussian Surfels~\cite{dai2024gaussian} flatten 3D Gaussians and add a monocular-normal prior, and RaDe-GS~\cite{zhang2024rade} rasterizes depth via closed-form ray-splat intersection on standard 3D Gaussians. More recent work, such as QGS~\cite{zhang2025qgs}, GausSurf~\cite{wang2024gaussurf}, and GS-2M~\cite{nguyen2026gs2m}, continues along this line with the same training-time focus. Among neural-implicit methods, NeuS~\cite{wang2021neus}, VolSDF~\cite{yariv2021volsdf}, and Neuralangelo~\cite{li2023neuralangelo} learn signed distance functions directly from images and remain standard DTU baselines.

\subsection{Mesh Extraction from Gaussian Splatting}
\label{sec:related_mesh}

The dominant pipeline is TSDF fusion~\cite{curless1996volumetric} followed by Marching Cubes~\cite{lorensen1987marching}: depth maps are rendered from training viewpoints and integrated into a volumetric signed-distance grid. PGSR~\cite{chen2024pgsr}, 2DGS~\cite{huang20242dgs}, and RaDe-GS~\cite{zhang2024rade} all default to this pipeline, as do recent methods such as QGS~\cite{zhang2025qgs} and GS-2M~\cite{nguyen2026gs2m}. Alternatives change the extraction pipeline: Screened Poisson on surface-aligned Gaussians (SuGaR, \citenp{guedon2024sugar}), stereo-guided depth fusion (GS2Mesh, \citenp{wolf2024gs2mesh}), differentiable Delaunay extraction during training (MILo, \citenp{guedon2025milo}), and Marching Tetrahedra on opacity fields (GOF, \citenp{yu2024gof}) or sorted opacity fields (SOF, \citenp{radl2025sof}).

The closest works filter with related signals at other stages or in other regimes. AGS-Mesh~\cite{ren2025agsmesh} acts on the observations that enter TSDF fusion with its own extractor. This extractor drops pixels on depth edges, weights the remaining ones by normal agreement and viewing angle, and builds the surface on an octree (IsoOctree) in place of a uniform voxel grid. During \emph{training}, it also filters depth and normal supervision against pretrained monocular priors with fixed thresholds. DN-Splatter~\cite{turkulainen2024dn} likewise injects sensor-depth and monocular-normal priors during optimization. Both target indoor RGB-D captures. TSPE-GS~\cite{xu2026tspegs} is, like ours, training-free and extraction-time, but targets semi-transparent surfaces by extracting multi-modal depth from transmittance level sets, a different failure mode addressed by a different mechanism. CoMe~\cite{radl2026come} learns per-primitive confidence during training to balance photometric and geometric supervision and leaves extraction unchanged, and self-constrained TSDF priors~\cite{noda2026selfconstrained} regularize Gaussians during training with a depth-fused TSDF grid. SelfFence differs from all of the above in three ways. It keeps the standard TSDF extractor of the RGB-only pipeline and only masks its input, so it applies to a model that is already trained. It uses only signals internal to the renderer (no sensor depth, no monocular priors, no learned confidence). Its thresholds come from each image's own statistics, so a single configuration transfers across backbones and datasets.

\subsection{Per-Pixel Reliability Cues in MVS and GS Extraction}
\label{sec:related_mvs}

Per-pixel reliability cues are a cornerstone of classical MVS. The original TSDF fusion~\cite{curless1996volumetric} already down-weighted grazing observations with a continuous view-angle weight, while modern GS implementations inherit the volumetric-SDF formulation but fuse uniformly. COLMAP~\cite{schoenberger2016mvs} tests photometric and geometric consistency during PatchMatch view selection, and Gipuma~\cite{galliani2015massively} aggregates photo-consistency while propagating depth and normal hypotheses. Both also filter depth and normal maps before fusion, with fixed thresholds checked across views. SelfFence ports the tradition to TSDF integration on a trained renderer's own per-image distributions. The depth-incidence axis is the direct analogue of classical view-angle pruning. The normal-consistency axis is a within-view agreement check between rendered and depth-derived normals, available in renderers that expose per-pixel normals. Both replace the fixed-threshold convention with a per-image self-calibrated fence.

\section{\uppercase{Method}}
\label{sec:method}

\subsection{Preliminaries}
\label{sec:prelim}

A Gaussian Splatting model with $K$ training viewpoints renders a depth map $D_k$ and a normal map $\mathbf{N}_k$ for each view $k$. Surface meshes are commonly extracted by fusing the rendered depth maps into a truncated signed distance function (TSDF)~\cite{curless1996volumetric} on a voxel grid
\begin{equation}
\text{TSDF}(\mathbf{v}) = \frac{\sum_{k=1}^{K} w_k(\mathbf{v})\,\psi_k(\mathbf{v})}{\sum_{k=1}^{K} w_k(\mathbf{v})},
\label{eq:tsdf}
\end{equation}
where $\mathbf{v}$ denotes a voxel position in the 3D grid, $\psi_k(\mathbf{v})$ is the truncated signed distance observed from view $k$, and $w_k(\mathbf{v})$ is the integration weight. A mesh is then extracted via Marching Cubes~\cite{lorensen1987marching}.

In standard pipelines, valid projected observations receive uniform weight once basic validity checks pass. An unreliable depth observation in one view therefore influences the TSDF as strongly as a reliable one. Our approach modifies this stage by setting $w_k(\mathbf{v}) = 0$ whenever the pixel that observes $\mathbf{v}$ in view $k$ fails a per-pixel geometric reliability test, using signals already available from the renderer.

\subsection{Unreliable Observations in TSDF Fusion}
\label{sec:analysis}

\begin{figure*}[t]
\centering
\includegraphics[width=\textwidth]{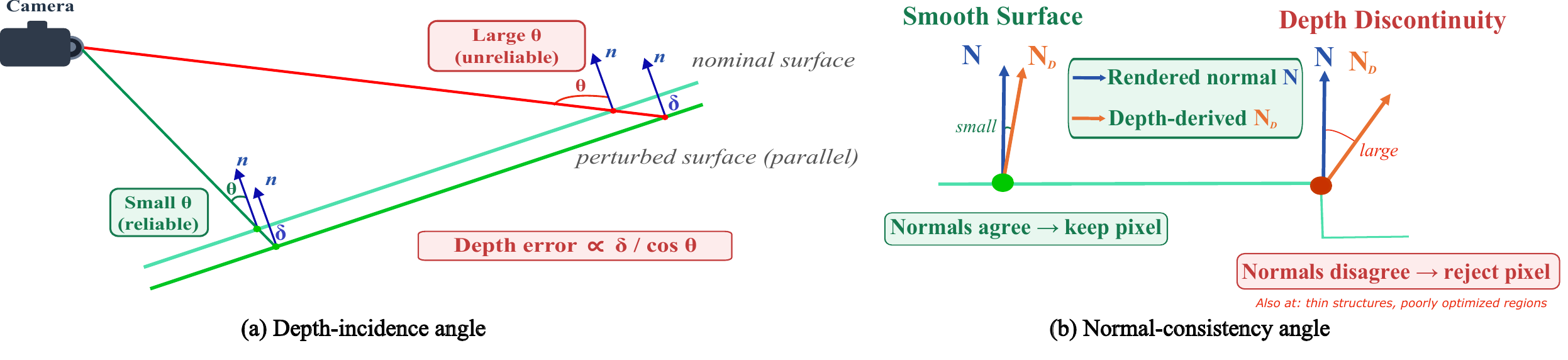}
\caption{The two SelfFence axes. (a)~Depth-incidence angle: a surface perturbation $\delta$ along the normal shifts the rendered depth by $\delta/\cos\theta$, so grazing pixels amplify rendered-depth error by $\sec\theta$. (b)~Normal-consistency angle: the rendered normal $\mathbf{N}$ and the depth-derived normal $\mathbf{N}_D$ agree on smooth surfaces and disagree at depth discontinuities, thin structures, and poorly optimized regions.}
\label{fig:concept}
\end{figure*}

We identify two types of unreliable observations that can degrade mesh quality when integrated into TSDF fusion. Figure~\ref{fig:concept} illustrates both geometrically.

\begin{figure*}[t]
\centering
\includegraphics[width=0.7\textwidth]{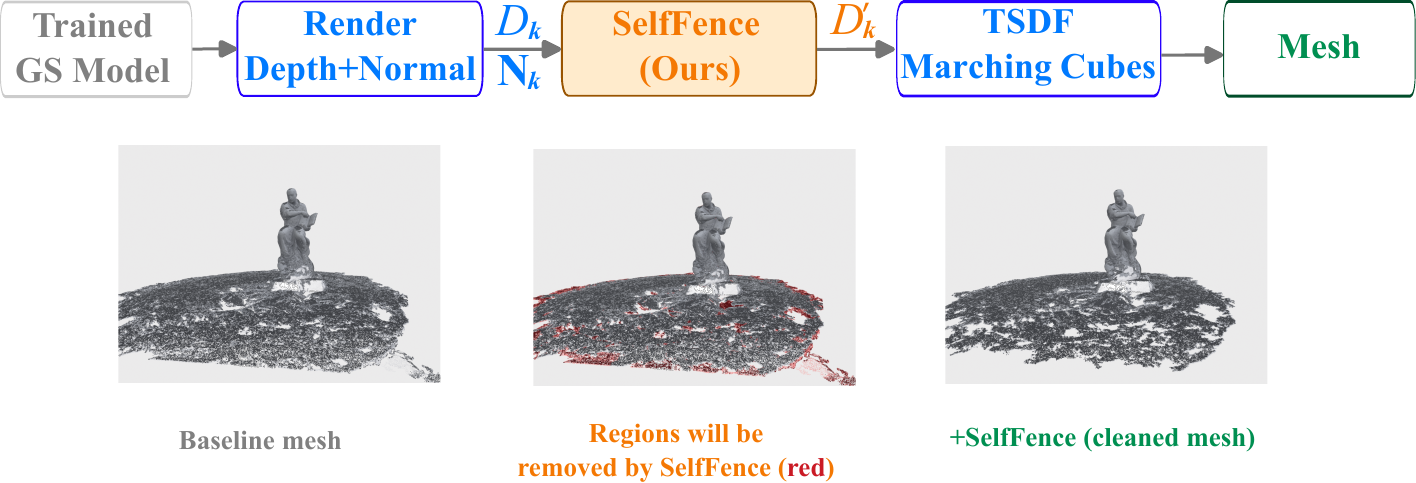}
\caption{Per-view SelfFence pipeline. The trained model renders a depth map $D_k$ and a normal map $\mathbf{N}_k$. SelfFence fences the depth-incidence and normal-consistency angle maps with their per-image $\mathrm{median}+2\sigma$ (Eqs.~\eqref{eq:pfsf_statband}--\eqref{eq:pfsf_cap}, with an $80^\circ$ fallback on the depth axis when the fence exceeds $90^\circ$) and passes the masked depth $D'_k$ to standard TSDF integration~\cite{curless1996volumetric} and Marching Cubes~\cite{lorensen1987marching}. Bottom: baseline mesh, the regions SelfFence removes (red), and the cleaned mesh.}
\label{fig:pipeline}
\end{figure*}

\subsubsection{Depth-Incidence Angle}
\label{sec:cue_depth}

Let $\mathbf{p} = (u, v)$ denote a pixel, $\tilde{\mathbf{d}}(\mathbf{p}) = \mathbf{K}^{-1}[u,v,1]^\top$ its camera ray (with $\mathbf{K}$ the camera intrinsic matrix), and $\mathbf{d}(\mathbf{p}) = \tilde{\mathbf{d}}(\mathbf{p})/\|\tilde{\mathbf{d}}(\mathbf{p})\|$ its unit direction. Let $D(\mathbf{p})$ be the rendered depth and $\mathbf{N}(\mathbf{p})$ the rendered unit surface normal. We estimate a depth-derived normal $\mathbf{N}_D$ by central differencing of the back-projected 3D points $\mathbf{P}(\mathbf{p}) = D(\mathbf{p})\,\tilde{\mathbf{d}}(\mathbf{p})$,
\begin{equation}
\mathbf{N}_D(\mathbf{p}) = \mathbf{w}/\|\mathbf{w}\|,\qquad \mathbf{w} = \Delta_u\mathbf{P}(\mathbf{p}) \times \Delta_v\mathbf{P}(\mathbf{p}),
\label{eq:depth_normal}
\end{equation}
where $\Delta_u\mathbf{P}$ and $\Delta_v\mathbf{P}$ are the central differences of the back-projected points along $u$ and $v$, excluding border pixels. The \emph{depth-incidence angle} is
\begin{equation}
\alphad(\mathbf{p}) = \arccos\!\big(|\mathbf{d}(\mathbf{p}) \cdot \mathbf{N}_D(\mathbf{p})|\big),
\label{eq:alpha_d}
\end{equation}
where the absolute value removes the sign ambiguity of the depth-derived normal direction. For a locally planar surface, a perturbation $\delta$ along the normal produces a depth perturbation of order $\delta/\cos\alphad$: at $80^\circ$ the depth perturbation is amplified by roughly $5.76\times$, nearly doubling over the next five degrees ($11.47\times$ at $85^\circ$) and diverging as $\alphad \to 90^\circ$. This divergence is the geometric reason oblique observations inject disproportionate noise into voxel-scale TSDF averaging, and the origin of the $80^\circ$ fallback of Section~\ref{sec:why_both}. We use $\mathbf{N}_D$ because the amplification argument concerns the depth-implied geometry.

\subsubsection{Normal-Consistency Angle}
\label{sec:cue_normal}

A second source of unreliable observations arises when the rendered surface normal $\mathbf{N}(\mathbf{p})$ disagrees with the depth-derived normal $\mathbf{N}_D(\mathbf{p})$. We define the \emph{normal-consistency angle}
\begin{equation}
\alphan(\mathbf{p}) = \arccos\!\big(|\mathbf{N}(\mathbf{p}) \cdot \mathbf{N}_D(\mathbf{p})|\big),
\label{eq:alpha_n}
\end{equation}
where, as in Eq.~\eqref{eq:alpha_d}, the absolute value removes the sign ambiguity of $\mathbf{N}_D$. When $\alphan$ is large, the rendered normals suggest one surface orientation while the depth values imply another. In practice, large disagreement concentrates at depth discontinuities, where finite differences cross object boundaries, and at thin structures, where contributions from opposite sides of a surface mix within a single pixel. It also appears where the planar or surfel primitive mismatches the local geometry, and in poorly optimized regions, where depth and normal predictions have not settled into a mutually consistent geometry.

\subsection{SelfFence}
\label{sec:selffence}

A natural way to suppress unreliable observations is to compare the per-pixel angles $\alphad$ and $\alphan$ against scalar thresholds. Freezing each threshold to a hand-set scalar in advance, however, has no principled reason to transfer across backbones or datasets. SelfFence instead derives each threshold per image and per axis from the angle distribution of that image. Both axis tests operate on per-pixel signals already available from the rendered depth and normal maps, so no additional inference or training is required.

\subsubsection{Per-Image Fence}
\label{sec:pfsf}

For each axis $c \in \{\mathrm{d}, \mathrm{n}\}$ and each view $k$, let $\alpha_c^{(k)}(\mathbf{p})$ denote the per-pixel angle of Eq.~\eqref{eq:alpha_d} (for $c = \mathrm{d}$) or Eq.~\eqref{eq:alpha_n} (for $c = \mathrm{n}$) on view $k$, and let $V_k^c$ be the pixels over which its statistics are taken. The two tests run in sequence: the depth axis uses all pixels with valid depth, $V_k^{\mathrm{d}} = \{\mathbf{p}: D_k(\mathbf{p}) > 0\}$, and the normal axis uses $V_k^{\mathrm{n}}$, the pixels of $V_k^{\mathrm{d}}$ that pass the depth test. We compute the per-image \emph{fence}
\begin{equation}
\tilde{\theta}_c^{(k)} = \mathrm{median}\!\left(\alpha_c^{(k)}|_{V_k^c}\right) + 2\,\sigma\!\left(\alpha_c^{(k)}|_{V_k^c}\right),
\label{eq:pfsf_statband}
\end{equation}
where $\sigma(\cdot)$ is the standard deviation over $V_k^c$, and reject pixels whose angle on this axis exceeds the fence. The $2\sigma$ multiplier is a widely used one-sided outlier threshold. It fixes only how far into the upper tail the fence sits, while the fence's location follows each image's own median and spread. The per-image angle distributions are skewed and far from normal (Section~\ref{sec:discussion}).

\subsubsection{Geometric Fallback}
\label{sec:why_both}

The data-derived fence in Eq.~\eqref{eq:pfsf_statband} exceeds $90^\circ$ when a per-image angle distribution is broad or shifted toward grazing angles, which depends on view, dataset, and backbone. Without a fallback, views with such a fence would receive no filtering (per-pixel angles are bounded by $90^\circ$ by construction), while the other views still improve the average metric, hiding the silent failure on the worst views. To prevent this, we apply an $80^\circ$ geometric grazing-angle bound (denoted $\thetacap$) to the depth axis only, where the $\sec\theta$ divergence of Section~\ref{sec:cue_depth} gives it a geometric meaning:
\begin{equation}
\thetad^{(k)} = \begin{cases} \thetastatd^{(k)} & \thetastatd^{(k)} \le 90^\circ \\[1pt] \thetacap & \text{otherwise}\end{cases},
\qquad
\thetan^{(k)} = \thetastatn^{(k)}.
\label{eq:pfsf_cap}
\end{equation}
In practice the depth-axis fence exceeds $90^\circ$ on $11$ to $31\%$ of DTU views and on $82$ to $85\%$ of T\&T views, depending on the backbone, so the fallback governs most depth-axis filtering on T\&T. There, the self-calibration comes mainly from the normal axis (Section~\ref{sec:alternatives}). The normal axis needs no fallback in practice: over all views of the six combinations, its fence exceeded $90^\circ$ once.

\subsubsection{Combined Filtering and Mesh Extraction}
\label{sec:combine}

A pixel is \emph{kept} if and only if both axis tests pass. For each valid pixel $\mathbf{p}$ in view $k$ we define the SelfFence mask
\begin{equation}
M_k(\mathbf{p}) = \mathbf{1}\!\left[\alphad^{(k)}(\mathbf{p}) \le \thetad^{(k)}\right] \,\cdot\, \mathbf{1}\!\left[\alphan^{(k)}(\mathbf{p}) \le \thetan^{(k)}\right]
\label{eq:selffence_mask}
\end{equation}
and set $M_k(\mathbf{p}) = 0$ at invalid pixels. Writing $\pi_k(\mathbf{v})$ for the pixel onto which voxel $\mathbf{v}$ projects in view $k$, SelfFence gates the TSDF integration weight in Eq.~\eqref{eq:tsdf} by this mask, $w_k(\mathbf{v}) = M_k(\pi_k(\mathbf{v}))\,w_k^0(\mathbf{v})$, where $w_k^0(\mathbf{v})$ is the baseline (uniform) weight. Rejected pixels contribute zero weight, while surviving pixels are fused exactly as in the baseline pipeline. Apart from the two universal constants $2\sigma$ and $\thetacap = 80^\circ$, no scene-, dataset-, or backbone-dependent threshold is set: the fences $\thetad^{(k)}, \thetan^{(k)}$ are computed from each rendered image, as shown in Figure~\ref{fig:pipeline}. SelfFence is thus a drop-in replacement for the fixed-threshold check in TSDF-based GS mesh extraction: it applies unchanged to any such pipeline that renders per-pixel depth and normals, with no retraining and no per-dataset tuning.

\paragraph{Implementation details.} Depth-derived normals come from central differences of the back-projected depth. Pixels where this normal cannot be computed, such as at the image border, are rejected.

\section{\uppercase{Experiments}}
\label{sec:experiments}

\subsection{Experimental Setup}
\label{sec:setup}

\paragraph{Datasets and metrics.} We evaluate on \textbf{DTU}~\cite{jensen2014dtu} (15 scans following 2DGS, \citenp{huang20242dgs}) using Chamfer Distance (CD, mm, $\downarrow$, mean of accuracy and completeness), and on \textbf{Tanks and Temples}~\cite{knapitsch2017tanks} (6 scenes) using the official F-score ($\uparrow$).

\paragraph{Backbones and protocols.}
We apply SelfFence to three architecturally distinct backbones while modifying only the extraction stage: PGSR~\cite{chen2024pgsr} (planar-based Gaussians, official Code\_V1.0), 2DGS~\cite{huang20242dgs} (2D surfels, official release), and RaDe-GS~\cite{zhang2024rade} (rasterized depth, latest official release), giving six backbone $\times$ dataset combinations. Each is measured against that backbone's \emph{official} mesh-extraction pipeline on the same trained checkpoint, with no retraining. PGSR's official extraction enables its $80^\circ$ filter on T\&T but not on DTU, and we keep this setting. For RaDe-GS on T\&T we enable the optional $80^\circ$ depth filter of its released code, which scores higher than its default ($0.514$ vs.\ $0.512$). Both settings are below SelfFence ($0.526$). The two universal constants ($2\sigma$, $80^\circ$) are held fixed across all six combinations, with no scene-, backbone-, or dataset-specific tuning.

\subsection{Main Results}
\label{sec:main_results}

Table~\ref{tab:headline} summarizes the six backbone $\times$ dataset combinations: under a single fixed configuration, SelfFence improves the mean on every one of them and wins $59$ of $63$ backbone-scene cases ($93.7\%$). Extraction is deterministic for a trained model, so we test significance across scenes. A paired test over the 63 cases shows that an improvement this consistent is very unlikely to arise by chance ($p < 10^{-9}$). All four per-scene regressions are analyzed in Section~\ref{sec:discussion}.

\begin{table}[!t]
\centering
\caption{Cross-combination summary vs.\ each backbone's official extraction (CD: mean Chamfer Distance in mm $\downarrow$, F: mean T\&T F-score $\uparrow$, $\Delta\%$ relative to the baseline mean). One fixed configuration for every row. Per-scene wins aggregate to $59/63$ ($93.7\%$).}
\label{tab:headline}
\vspace{4pt}
\small
\resizebox{\columnwidth}{!}{%
\begin{tabular}{@{}llcccc@{}}
\toprule
Backbone & Dataset & Baseline & + SelfFence & $\Delta\%$ & Scene wins \\
\midrule
PGSR    & DTU (CD $\downarrow$)        & 0.520 & \textbf{0.489} & $-5.9\%$  & 15/15 \\
2DGS    & DTU (CD $\downarrow$)        & 0.768 & \textbf{0.726} & $-5.5\%$  & 15/15 \\
RaDe-GS & DTU (CD $\downarrow$)        & 0.505 & \textbf{0.481} & $-4.6\%$  & 13/15 \\
\midrule
PGSR    & T\&T (F$\uparrow$)    & 0.506 & \textbf{0.518} & $+2.2\%$  & 5/6 \\
2DGS    & T\&T (F$\uparrow$)    & 0.326 & \textbf{0.371} & $+13.8\%$ & 5/6 \\
RaDe-GS & T\&T (F$\uparrow$)    & 0.514 & \textbf{0.526} & $+2.3\%$  & 6/6 \\
\bottomrule
\end{tabular}%
}
\end{table}

\begin{figure*}[!t]
\centering
\includegraphics[width=\textwidth]{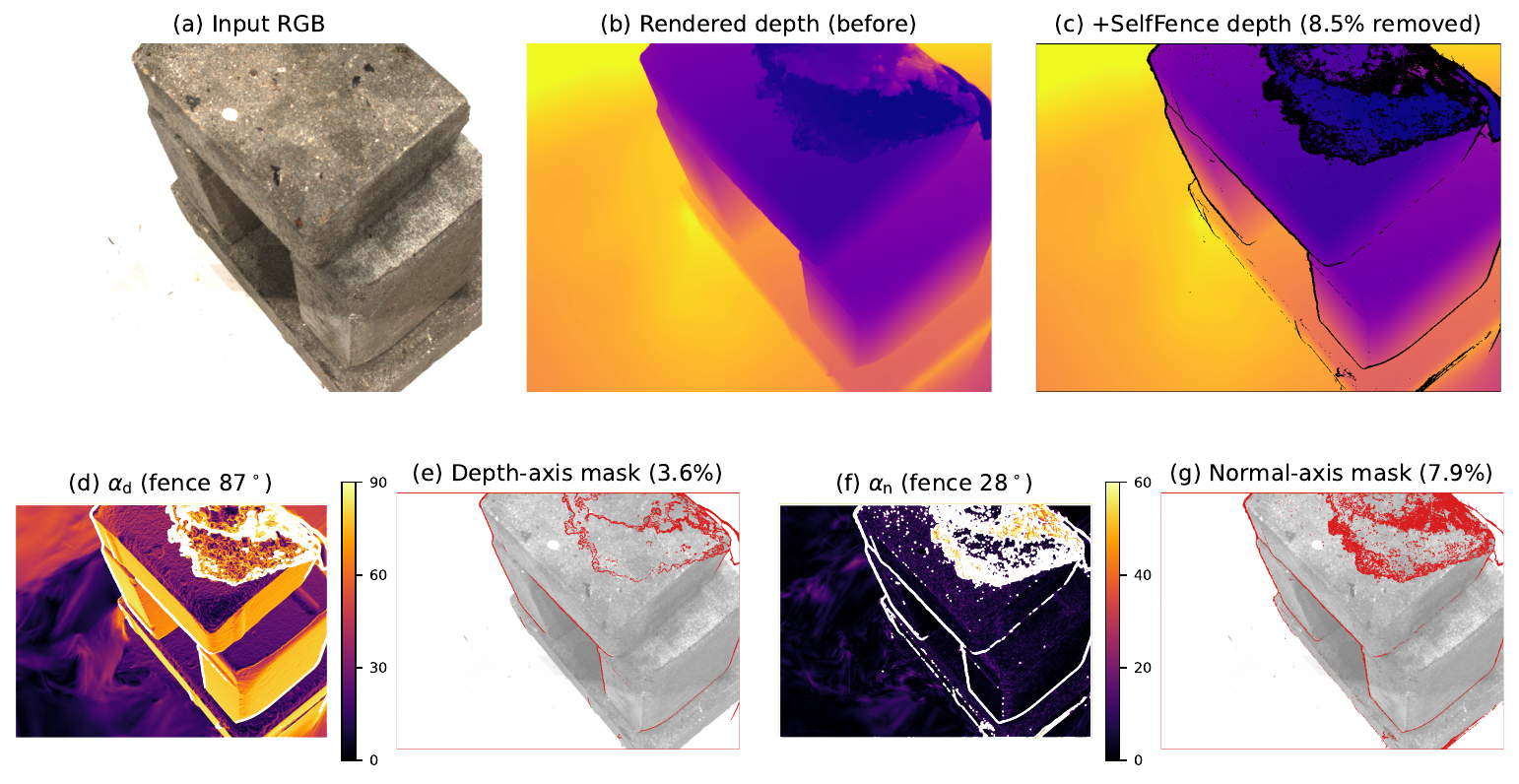}
\caption{Per-pixel behavior on a high-reject PGSR view (DTU scan40). Top: (a)~input RGB, (b)~rendered depth, (c)~filtered depth (rejected pixels black). Bottom: each cue's angle map with its per-image fence (white contour) and drop mask (red): (d,e)~depth-incidence, (f,g)~normal-consistency.}
\label{fig:analysis}
\end{figure*}

\paragraph{DTU.} Table~\ref{tab:pgsr_dtu} places the filtered PGSR among published methods and lists the 2DGS and RaDe-GS pairs below. Our PGSR reproduction runs the released extraction and evaluation code and matches its reported no-ICP mean ($0.520$ against $0.52$). Adding SelfFence yields $0.489$\,mm ($-5.9\%$), improving every one of the 15 scans. Its mean is lower than that of every published method in the table, and it is best on 12 of 15 scans and second best on the remaining three. The gains hold within-method on the other backbones: $0.768 \to 0.726$ ($-5.5\%$, 15/15 scene wins) for 2DGS and $0.505 \to 0.481$ ($-4.6\%$, 13/15) for RaDe-GS. Figure~\ref{fig:analysis} shows the per-pixel filtering on a high-reject scan40 view.

\begin{table*}[!t]
\centering
\caption{DTU per-scene Chamfer Distance (mm $\downarrow$). Top: PGSR with published comparisons, ranked per column (\colorbox{red!25}{best}, \colorbox{orange!25}{second-best}). 3DGS and SuGaR values as reported by 2DGS~\cite{huang20242dgs}. Our rows use the standard no-ICP protocol. Bottom: 2DGS and RaDe-GS, official extraction vs.\ SelfFence (bold: better within each pair).}
\label{tab:pgsr_dtu}
\vspace{4pt}
\resizebox{\textwidth}{!}{%
\begin{tabular}{@{}lccccccccccccccc|c@{}}
\toprule
Scan & 24 & 37 & 40 & 55 & 63 & 65 & 69 & 83 & 97 & 105 & 106 & 110 & 114 & 118 & 122 & Mean \\
\midrule
\multicolumn{17}{@{}l@{}}{\emph{implicit (NeRF-SDF)}} \\
VolSDF~\cite{yariv2021volsdf}            & 1.14 & 1.26 & 0.81 & 0.49 & 1.25 & 0.70 & 0.72 & 1.29 & 1.18 & 0.70 & 0.66 & 1.08 & 0.42 & 0.61 & 0.55 & 0.86 \\
NeuS~\cite{wang2021neus}                 & 1.00 & 1.37 & 0.93 & 0.43 & 1.10 & 0.65 & 0.57 & 1.48 & 1.09 & 0.83 & 0.52 & 1.20 & 0.35 & 0.49 & 0.54 & 0.84 \\
Neuralangelo~\cite{li2023neuralangelo}   & 0.37 & 0.72 & 0.35 & 0.35 & 0.87 & \best{0.54} & 0.53 & 1.29 & 0.97 & 0.73 & 0.47 & 0.74 & 0.32 & 0.41 & 0.43 & 0.61 \\
\midrule
\multicolumn{17}{@{}l@{}}{\emph{explicit (Gaussian Splatting)}} \\
3DGS~\cite{kerbl2023gaussian}            & 2.14 & 1.53 & 2.08 & 1.68 & 3.49 & 2.21 & 1.43 & 2.07 & 2.22 & 1.75 & 1.79 & 2.55 & 1.53 & 1.52 & 1.50 & 1.96 \\
SuGaR~\cite{guedon2024sugar}             & 1.47 & 1.33 & 1.13 & 0.61 & 2.25 & 1.71 & 1.15 & 1.63 & 1.62 & 1.07 & 0.79 & 2.45 & 0.98 & 0.88 & 0.79 & 1.33 \\
GOF~\cite{yu2024gof}                     & 0.50 & 0.82 & 0.37 & 0.37 & 1.12 & 0.74 & 0.73 & 1.18 & 1.29 & 0.68 & 0.77 & 0.90 & 0.42 & 0.66 & 0.49 & 0.74 \\
MILo~\cite{guedon2025milo}               & 0.43 & 0.74 & \second{0.34} & 0.37 & 0.80 & 0.74 & 0.70 & 1.21 & 1.22 & 0.66 & 0.62 & 0.80 & 0.37 & 0.76 & 0.48 & 0.68 \\
QGS~\cite{zhang2025qgs}                  & 0.38 & 0.62 & 0.37 & 0.38 & \best{0.75} & \second{0.55} & 0.51 & 1.12 & 0.68 & 0.61 & \best{0.46} & 0.58 & 0.35 & 0.41 & 0.40 & 0.54 \\
GS-2M~\cite{nguyen2026gs2m}              & 0.40 & 0.59 & 0.38 & 0.35 & \best{0.75} & \second{0.55} & 0.59 & \second{1.06} & \second{0.62} & 0.59 & 0.47 & \second{0.48} & 0.34 & \second{0.36} & 0.37 & 0.53 \\
\midrule
PGSR (our reproduction)                  & \second{0.360} & \second{0.547} & 0.414 & \second{0.349} & 0.783 & 0.577 & \second{0.487} & 1.068 & 0.640 & \second{0.587} & 0.472 & 0.502 & \second{0.303} & 0.372 & \second{0.339} & \second{0.520} \\
PGSR + SelfFence                         & \best{0.346} & \best{0.488} & \best{0.332} & \best{0.339} & \second{0.752} & \second{0.550} & \best{0.455} & \best{1.011} & \best{0.610} & \best{0.555} & \second{0.462} & \best{0.470} & \best{0.291} & \best{0.350} & \best{0.331} & \best{0.489} \\
\specialrule{\heavyrulewidth}{\aboverulesep}{1.5pt}\specialrule{\heavyrulewidth}{0pt}{\belowrulesep}
2DGS (our reproduction)                  & 0.515 & 0.783 & 0.360 & 0.425 & 0.988 & 0.912 & 0.829 & 1.227 & 1.197 & 0.640 & 0.724 & 1.330 & 0.413 & 0.686 & 0.484 & 0.768 \\
2DGS + SelfFence                         & \textbf{0.492} & \textbf{0.682} & \textbf{0.319} & \textbf{0.415} & \textbf{0.914} & \textbf{0.848} & \textbf{0.772} & \textbf{1.174} & \textbf{1.152} & \textbf{0.627} & \textbf{0.703} & \textbf{1.236} & \textbf{0.401} & \textbf{0.675} & \textbf{0.473} & \textbf{0.726} \\
\midrule
RaDe-GS (our reproduction)               & 0.376 & 0.505 & 0.276 & \textbf{0.308} & 0.786 & 0.481 & 0.454 & 1.077 & 0.867 & 0.520 & \textbf{0.359} & 0.576 & 0.313 & 0.326 & 0.343 & 0.505 \\
RaDe-GS + SelfFence                      & \textbf{0.357} & \textbf{0.458} & \textbf{0.274} & 0.317 & \textbf{0.755} & \textbf{0.479} & \textbf{0.411} & \textbf{1.017} & \textbf{0.820} & \textbf{0.487} & 0.360 & \textbf{0.530} & \textbf{0.299} & \textbf{0.324} & \textbf{0.334} & \textbf{0.481} \\
\bottomrule
\end{tabular}%
}
\end{table*}

\begin{figure*}[!t]
\centering
\includegraphics[width=0.78\textwidth]{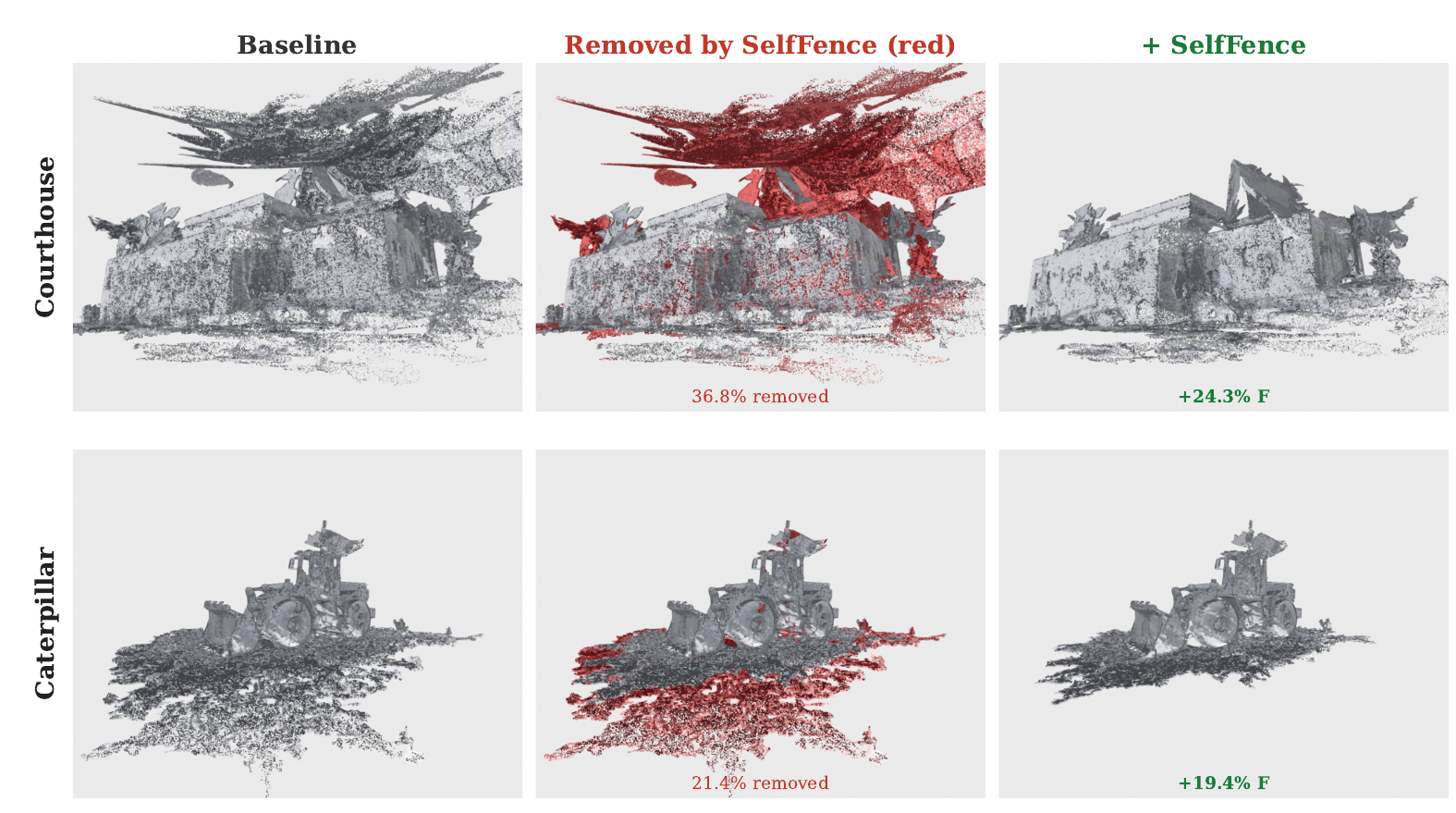}
\caption{Qualitative cleanup on 2DGS Tanks and Temples (rows: Courthouse, Caterpillar). Left to right: baseline, baseline vertices without a counterpart in the filtered mesh (red), result. The same per-image rule removes $21$--$37\%$ of the baseline vertices, mostly floaters away from the surface, raising F-score by $+19.4\%$ to $+24.3\%$.}
\label{fig:tnt_qual}
\end{figure*}

\paragraph{Tanks and Temples.} Table~\ref{tab:tnt} places the filtered RaDe-GS among published methods and lists the PGSR and 2DGS pairs below. RaDe-GS + SelfFence has the highest mean in the comparison ($0.526$), ahead of CoMe ($0.521$) and Neuralangelo ($0.50$). Within-method, SelfFence improves 5 of 6 scenes on PGSR (mean $+2.2\%$, with the largest single gain on Truck at $+9.1\%$), 5 of 6 on 2DGS (mean $+13.8\%$, the largest within-method delta, with per-scene gains up to $+24.3\%$), and 6 of 6 on RaDe-GS ($+2.3\%$). The two regressions, PGSR Courthouse ($-3.7\%$) and 2DGS Meetingroom ($-12.9\%$), are analyzed in Section~\ref{sec:discussion}. Figure~\ref{fig:tnt_qual} shows the cleanup qualitatively on Courthouse and Caterpillar.

\begin{table}[!t]
\centering
\caption{Tanks and Temples per-scene F-score ($\uparrow$). Top: RaDe-GS with published comparisons, ranked per column (\colorbox{red!25}{best}, \colorbox{orange!25}{second-best}). Prior methods as reported by GOF~\cite{yu2024gof}, at two decimals, and CoMe as reported by its authors~\cite{radl2026come}. Our rows use three decimals under each backbone's official protocol. Bottom: PGSR and 2DGS, official extraction vs.\ SelfFence (bold: better within each pair).}
\label{tab:tnt}
\vspace{4pt}
\resizebox{\columnwidth}{!}{%
\begin{tabular}{@{}lcccccc|c@{}}
\toprule
 & Barn & Caterp. & Court. & Ignatius & Meet. & Truck & Mean \\
\midrule
\multicolumn{8}{@{}l@{}}{\emph{implicit (NeRF-SDF)}} \\
NeuS~\cite{wang2021neus}             & 0.29 & 0.29 & 0.17 & \second{0.83} & 0.24 & 0.45 & 0.38 \\
Neuralangelo~\cite{li2023neuralangelo} & \best{0.70} & 0.36 & \second{0.28} & \best{0.89} & 0.32 & 0.48 & 0.50 \\
\midrule
\multicolumn{8}{@{}l@{}}{\emph{explicit (Gaussian Splatting)}} \\
SuGaR~\cite{guedon2024sugar}         & 0.14 & 0.16 & 0.08 & 0.33 & 0.15 & 0.26 & 0.19 \\
3DGS~\cite{kerbl2023gaussian}        & 0.13 & 0.08 & 0.09 & 0.04 & 0.01 & 0.19 & 0.09 \\
GOF~\cite{yu2024gof}                 & 0.51 & 0.41 & \second{0.28} & 0.68 & 0.28 & 0.59 & 0.46 \\
CoMe~\cite{radl2026come}             & 0.534 & \best{0.472} & \best{0.333} & 0.782 & 0.372 & \second{0.634} & \second{0.521} \\
\midrule
RaDe-GS (our reproduction)           & 0.683 & 0.412 & 0.173 & 0.802 & \second{0.403} & 0.613 & 0.514 \\
RaDe-GS + SelfFence                  & \second{0.685} & \second{0.426} & 0.182 & 0.804 & \best{0.407} & \best{0.655} & \best{0.526} \\
\specialrule{\heavyrulewidth}{\aboverulesep}{1.5pt}\specialrule{\heavyrulewidth}{0pt}{\belowrulesep}
PGSR (our reproduction)              & 0.652 & 0.444 & \textbf{0.206} & 0.810 & 0.321 & 0.604 & 0.506 \\
PGSR + SelfFence                     & \textbf{0.656} & \textbf{0.453} & 0.198 & \textbf{0.813} & \textbf{0.326} & \textbf{0.659} & \textbf{0.518} \\
\midrule
2DGS (our reproduction)              & 0.459 & 0.239 & 0.133 & 0.502 & \textbf{0.183} & 0.443 & 0.326 \\
2DGS + SelfFence                     & \textbf{0.523} & \textbf{0.285} & \textbf{0.165} & \textbf{0.585} & 0.159 & \textbf{0.512} & \textbf{0.371} \\
\bottomrule
\end{tabular}%
}
\end{table}

\subsection{Ablation}
\label{sec:ablation}

\paragraph{Per-axis contribution.} We isolate each cue by disabling the other in Eq.~\eqref{eq:selffence_mask} on 2DGS T\&T: the depth axis alone yields $+9.9\%$ in mean F-score, the normal axis alone $+6.2\%$, and the combined rule $+13.8\%$. Each cue contributes individually, and the combined rule improves on the stronger single axis, so the two cues are complementary. The normal axis helps even though 2DGS already penalizes the same rendered-versus-depth normal disagreement during training: the extraction-time test removes the tail that training leaves behind.

\paragraph{Fence, clip, or fallback.} SelfFence's defining choice is the conditional fallback of Eq.~\eqref{eq:pfsf_cap} on the depth axis: the data-derived fence when it is at most $90^\circ$, the $80^\circ$ cap otherwise. Table~\ref{tab:ablation_delta} compares it on all six combinations with \emph{no filter}, the \emph{fence only} (no fallback), and the fence \emph{clipped} at $80^\circ$ on every view, $\thetad^{(k)} = \min(\thetastatd^{(k)}, 80^\circ)$.

\begin{table}[t]
\centering
\caption{Depth-axis rule ablation across all six combinations (mean CD in mm $\downarrow$ on DTU, mean F $\uparrow$ on T\&T, $\Delta\%$ vs.\ each official baseline, \colorbox{red!25}{best per row}). Fence only, clipped, and SelfFence differ only on the depth axis, and all three keep the per-image fence on the normal axis. On PGSR and RaDe-GS T\&T the baseline already applies an $80^\circ$ filter (Section~\ref{sec:setup}).}
\label{tab:ablation_delta}
\vspace{4pt}
\resizebox{\columnwidth}{!}{%
\begin{tabular}{@{}lcccc@{}}
\toprule
Combo & No filter & Fence only & Clipped at $80^\circ$ & SelfFence \\
\midrule
PGSR DTU (CD$\downarrow$)     & 0.520            & 0.496 ($-4.7\%$) & \best{0.486 ($-6.6\%$)} & 0.489 ($-5.9\%$) \\
2DGS DTU (CD$\downarrow$)     & 0.768            & 0.732 ($-4.7\%$) & 0.747 ($-2.6\%$)        & \best{0.726 ($-5.5\%$)} \\
RaDe-GS DTU (CD$\downarrow$)  & 0.505            & 0.482 ($-4.4\%$) & 0.512 ($+1.5\%$)        & \best{0.481 ($-4.6\%$)} \\
\midrule
PGSR T\&T (F$\uparrow$)       & 0.502 ($-0.9\%$) & 0.505 ($-0.2\%$) & \best{0.520 ($+2.7\%$)} & 0.518 ($+2.2\%$) \\
2DGS T\&T (F$\uparrow$)       & 0.326            & 0.348 ($+6.7\%$) & 0.369 ($+13.2\%$)       & \best{0.371 ($+13.8\%$)} \\
RaDe-GS T\&T (F$\uparrow$)    & 0.512 ($-0.5\%$) & 0.514 ($-0.1\%$) & 0.524 ($+1.8\%$)        & \best{0.526 ($+2.3\%$)} \\
\bottomrule
\end{tabular}%
}
\end{table}

The \emph{fence only} does well on DTU but is unstable on T\&T (a near no-op on PGSR and RaDe-GS at $-0.2\%$ and $-0.1\%$, useful only on 2DGS at $+6.7\%$), because on T\&T the per-image depth fence exceeds $90^\circ$ on most views. \emph{Clipping} every fence at $80^\circ$ is best on PGSR but not portable: it raises RaDe-GS's DTU error by $1.5\%$. SelfFence is best on 4 of 6 combinations and second on the other two, and is the only rule in the table that improves all six combinations.

\paragraph{Sensitivity.} We sweep the two constants on PGSR DTU (all 15 scans), $\sigma$ from $1.5$ to $2.5$ and $\thetacap$ from $70^\circ$ to $85^\circ$, holding the other at its default. Every setting improves on the baseline. The cap sweep is nearly flat: mean CD moves by $0.5\%$ across the range. The $\sigma$ sweep is one-sided: a larger multiplier ($2.5$) changes the result by $0.2\%$, while a smaller one ($1.5$) filters too aggressively and loses most of the gain ($0.509$\,mm vs.\ $0.489$\,mm at the default, against a baseline of $0.520$\,mm). On 2DGS T\&T, where the fallback fires on most views, values of $\thetacap$ of $70^\circ$, $80^\circ$, and $85^\circ$ give mean F-scores of $0.373$, $0.371$, and $0.365$ against a baseline of $0.326$, each improving five of the six scenes, with Meetingroom regressing at every angle.

\begin{figure*}[!t]
\centering
\includegraphics[width=0.78\textwidth]{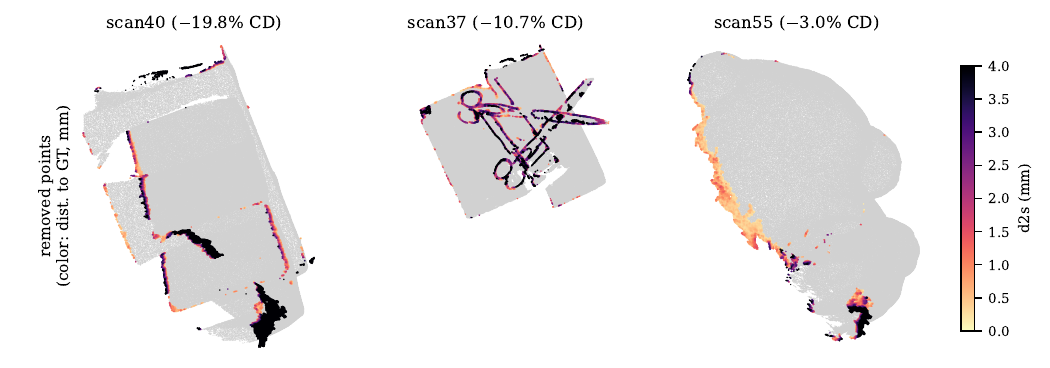}
\caption{Where the gain comes from (PGSR on DTU, top view, distances in the official evaluation frame). Baseline-mesh points removed by SelfFence, colored by distance to ground truth, over the kept mesh (gray): removals concentrate on floaters and depth-discontinuity ribbons.}
\label{fig:spatial_tradeoff}
\end{figure*}

\subsection{Comparison with Other Filtering Rules}
\label{sec:alternatives}

\paragraph{Fixed and global thresholds.} Replacing the per-image fences with constants tests the self-calibration itself. The fixed pair keeps PGSR's $80^\circ$ on the depth axis and takes the best of three normal thresholds tried on PGSR DTU ($10^\circ$, $20^\circ$, $30^\circ$). The global fence freezes each threshold at the median of SelfFence's own per-view fences on PGSR DTU. Table~\ref{tab:transfer} applies both, unchanged, to all six combinations. On PGSR DTU, where they were fitted, both score slightly better than SelfFence. Elsewhere the fixed pair falls below the official baseline on three combinations and the global fence on four, while SelfFence improves all six. SelfFence's strength is robustness: a constant can score higher where it happens to fit, as the fixed pair does on PGSR and RaDe-GS T\&T, but only SelfFence improves every combination. On T\&T, where the fallback sets most depth thresholds to $80^\circ$, the fixed pair differs from SelfFence mainly on the normal axis, so its drop on 2DGS T\&T shows that the per-image normal fence is what transfers there.

\begin{table}[t]
\centering
\caption{Transfer of the fixed and global thresholds fitted on PGSR DTU (mean CD in mm $\downarrow$ on DTU, mean F-score $\uparrow$ on T\&T, $\Delta\%$ vs.\ each combination's official baseline).}
\label{tab:transfer}
\vspace{4pt}
\resizebox{\columnwidth}{!}{%
\begin{tabular}{@{}lcccc@{}}
\toprule
 & Baseline & Fixed $80^\circ\!/10^\circ$ & Global fence & SelfFence \\
\midrule
PGSR DTU      & 0.520 & 0.485 ($-6.8\%$) & 0.479 ($-7.9\%$) & 0.489 ($-5.9\%$) \\
2DGS DTU      & 0.768 & 0.822 ($+7.1\%$) & 0.801 ($+4.4\%$) & 0.726 ($-5.5\%$) \\
RaDe-GS DTU   & 0.505 & 0.643 ($+27.5\%$) & 0.534 ($+5.8\%$) & 0.481 ($-4.6\%$) \\
PGSR T\&T     & 0.506 & 0.533 ($+5.4\%$) & 0.513 ($+1.3\%$) & 0.518 ($+2.2\%$) \\
2DGS T\&T     & 0.326 & 0.306 ($-6.4\%$) & 0.320 ($-1.9\%$) & 0.371 ($+13.8\%$) \\
RaDe-GS T\&T  & 0.514 & 0.545 ($+6.0\%$) & 0.503 ($-2.1\%$) & 0.526 ($+2.3\%$) \\
\midrule
Combinations improved & --- & 3/6 & 2/6 & \textbf{6/6} \\
\bottomrule
\end{tabular}%
}
\end{table}

\paragraph{Simple alternatives on PGSR DTU.} Table~\ref{tab:alternatives} compares SelfFence with simpler rules on the same PGSR DTU checkpoints. Dropping pixels whose rendered opacity is below 0.5 changes almost nothing. Cosine view-angle weighting, applied by keeping each pixel with probability $\cos\alphad$, gains less than half as much as SelfFence. A per-image quantile rule, which drops the highest-angle fraction of each view, matches SelfFence with keep fractions $0.95/0.97$ but loses ground at nearby settings, with one scan regressing by $34.9\%$ at $0.90/0.95$. The fixed pairs at $10^\circ$ and $20^\circ$ also match or slightly beat SelfFence here, but the best of them does not transfer to the other combinations (Table~\ref{tab:transfer}).

\begin{table}[t]
\centering
\caption{Simple alternatives on PGSR DTU (mean CD in mm $\downarrow$, $\Delta\%$ vs.\ no filter, scans improved). Fixed pairs: depth threshold $80^\circ$ / normal threshold. Quantile: per-image keep fractions, depth / normal.}
\label{tab:alternatives}
\vspace{4pt}
\footnotesize
\setlength{\tabcolsep}{4pt}
\begin{tabular}{@{}lccc@{}}
\toprule
Rule & CD & $\Delta\%$ & Scans improved \\
\midrule
No filter & 0.520 & --- & --- \\
Opacity below 0.5 & 0.520 & $-0.1$ & 11/15 \\
$\cos\alphad$ acceptance & 0.508 & $-2.4$ & 12/15 \\
Quantile $0.90 / 0.95$ & 0.503 & $-3.3$ & 13/15 \\
Quantile $0.97 / 0.98$ & 0.499 & $-4.1$ & 15/15 \\
Quantile $0.95 / 0.97$ & 0.490 & $-5.7$ & 15/15 \\
Fixed $80^\circ / 30^\circ$ & 0.492 & $-5.5$ & 15/15 \\
Fixed $80^\circ / 20^\circ$ & 0.489 & $-6.1$ & 15/15 \\
Fixed $80^\circ / 10^\circ$ & 0.485 & $-6.8$ & 15/15 \\
SelfFence & 0.489 & $-5.9$ & 15/15 \\
\bottomrule
\end{tabular}
\end{table}

\paragraph{Soft weighting.} Classical TSDF fusion weights each observation by its reliability. Besides the $\cos\alphad$ rule above, we test a soft ramp on the same two angles: each pixel is kept with a probability that falls from 1 at a fixed onset ($70^\circ$ depth, $15^\circ$ normal) to 0 at a per-image percentile of the angle ($0.95$ and $0.97$). Table~\ref{tab:soft} compares it with SelfFence on five combinations. Its mean is slightly better on four of them and worse on 2DGS DTU, but it improves fewer scenes over the official baseline (48 of 57, against 53 for SelfFence) and falls below it by up to $21.2\%$ in CD. SelfFence trades a small part of the mean for two constants, a deterministic mesh, and more reliable per-scene gains.

\begin{table}[t]
\centering
\caption{SelfFence vs.\ soft ramp: mean CD in mm $\downarrow$ on DTU and mean F-score $\uparrow$ on T\&T, and scenes improved over the official baseline (bold: more scenes improved). Soft: soft ramp.}
\label{tab:soft}
\vspace{4pt}
\footnotesize
\setlength{\tabcolsep}{4pt}
\begin{tabular}{@{}lcccc@{}}
\toprule
 & \multicolumn{2}{c}{Mean} & \multicolumn{2}{c}{Scenes improved} \\
 & SelfFence & Soft & SelfFence & Soft \\
\midrule
PGSR DTU     & 0.489 & 0.481 & 15/15 & 15/15 \\
2DGS DTU     & 0.726 & 0.739 & \textbf{15/15} & 12/15 \\
RaDe-GS DTU  & 0.481 & 0.476 & \textbf{13/15} & 10/15 \\
PGSR T\&T    & 0.518 & 0.521 & 5/6 & \textbf{6/6} \\
2DGS T\&T    & 0.371 & 0.373 & 5/6 & 5/6 \\
\midrule
Total & & & \textbf{53/57} & 48/57 \\
\bottomrule
\end{tabular}
\end{table}

\subsection{Analysis and Discussion}
\label{sec:discussion}

\paragraph{Shape of the angle distributions.} We checked statistically whether the per-image angles follow a normal distribution, and on nearly every training view they do not, for all six combinations and both angles. The normal-consistency angle has a long right tail, which is the part the fence removes.

\paragraph{Where the gain comes from.} The fence drops pixels above $\mathrm{median}+2\sigma$ per axis, a small per-image fraction, yet moves the aggregate metrics by $2.2\%$--$13.8\%$ across the six combinations, consistent with a TSDF integral dominated by a small tail of pathological contributions. Figure~\ref{fig:spatial_tradeoff} makes the tail explicit in mesh space: on scan40 the removed $4.1\%$ of points carry $61\%$ of the summed distance to the ground truth (capped at 20\,mm, as in the DTU evaluation). On scan55, the tightest case, the separation narrows. The per-scene gain tracks how much of the scene's error lives in this removable tail ($-19.8\%$ CD on scan40 and $-3.0\%$ on scan55).

\begin{figure*}[t]
\centering
\includegraphics[width=\textwidth]{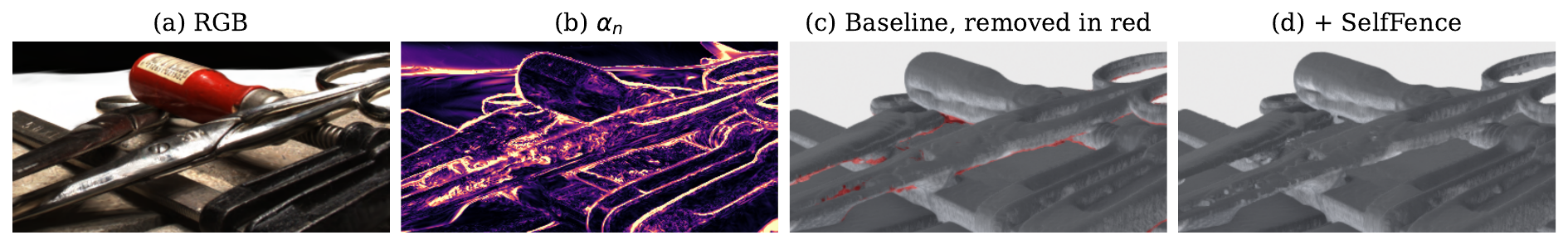}
\caption{Thin structures on PGSR DTU scan37, cropped from one training view. (a) RGB. (b) Normal-consistency angle $\alphan$, from $0^\circ$ (dark) to $60^\circ$ or more (bright), high along thin tools and depth edges. (c) Baseline mesh rendered from the same camera, with the vertices that SelfFence removes in red. (d) SelfFence mesh: the removals sit along depth edges and under the tools, and the thin blades and handles remain.}
\label{fig:thin}
\end{figure*}

\paragraph{Precision versus recall.} The improvement is consistently \emph{precision-first} (Table~\ref{tab:split}). On DTU the accuracy term improves by $12.4$--$14.3\%$ across the three backbones while completeness moves by about $4\%$ or less. On T\&T mean precision rises for every backbone (by $2.9\%$ to $28.3\%$) while mean recall stays within a few percent of the baseline, the expected behavior of an observation-pruning rule. The completeness loss is small and localized: on the three scans of Figure~\ref{fig:spatial_tradeoff}, the distance from ground truth to the mesh grows by more than $0.5$\,mm for $0.6$--$2.0\%$ of the ground-truth points, and these points lie on object flanks, which were already the worst-reconstructed regions before filtering. SelfFence thus mostly removes poorly reconstructed surface. Figure~\ref{fig:thin} shows the same on thin structures: the normal-consistency angle peaks along the tools, yet the filtered mesh keeps them.

\begin{table}[t]
\centering
\caption{Mean accuracy and completeness on DTU (mm, $\downarrow$) and mean precision and recall on T\&T ($\uparrow$), official baseline $\to$ SelfFence (bold: better of the two).}
\label{tab:split}
\vspace{4pt}
\footnotesize
\setlength{\tabcolsep}{4pt}
\begin{tabular}{@{}lcc@{}}
\toprule
 & Acc.\ / Prec. & Comp.\ / Recall \\
\midrule
PGSR DTU     & $0.514 \to \mathbf{0.447}$ & $\mathbf{0.526} \to 0.532$ \\
2DGS DTU     & $0.708 \to \mathbf{0.621}$ & $\mathbf{0.827} \to 0.831$ \\
RaDe-GS DTU  & $0.475 \to \mathbf{0.408}$ & $\mathbf{0.534} \to 0.555$ \\
PGSR T\&T    & $0.474 \to \mathbf{0.490}$ & $0.568 \to \mathbf{0.571}$ \\
2DGS T\&T    & $0.276 \to \mathbf{0.355}$ & $\mathbf{0.419} \to 0.411$ \\
RaDe-GS T\&T & $0.479 \to \mathbf{0.493}$ & $0.582 \to \mathbf{0.589}$ \\
\bottomrule
\end{tabular}
\end{table}

\paragraph{Regressions.} Of the 63 backbone-scene cases, SelfFence regresses on four: RaDe-GS DTU scan106 ($+0.2\%$, essentially a tie), RaDe-GS DTU scan55 ($+3.0\%$), PGSR T\&T Courthouse ($-3.7\%$), and 2DGS T\&T Meetingroom ($-12.9\%$). Meetingroom is the only large regression. It is 2DGS-specific, since the same scene improves on PGSR and RaDe-GS, and its recall loss ($-27.8\%$) outweighs its precision gain ($+16.0\%$): on this wide-field-of-view indoor scene the filter removes pixels that carry needed geometry. Pixel-level reliability tests alone may not suffice for 2DGS on this scene.

\paragraph{Overhead and limitations.} In one timed extraction of PGSR DTU scan65, SelfFence took $25.0$\,s against $25.9$\,s without it, and it needs no memory beyond the two angle maps of the current view. As an observation-pruning scheme, SelfFence trades some completeness for precision.

\section{\uppercase{Conclusion}}
\label{sec:conclusion}

We presented SelfFence, a training-free, extraction-time filter that generalizes the fixed angle thresholds of GS mesh extraction to a per-image, self-calibrated $\mathrm{median}+2\sigma$ fence on two complementary cues, depth incidence and normal consistency, with an $80^\circ$ geometric fallback where the fence becomes unphysical. A single fixed configuration improves all six backbone $\times$ dataset combinations (59 of 63 backbone-scene cases), reducing mean Chamfer Distance by up to $5.9\%$ on DTU and raising mean F-score by up to $13.8\%$ on T\&T. No fixed or global threshold we transferred does the same. SelfFence is a drop-in replacement for the fixed-threshold check in TSDF-based GS mesh extraction, with no retraining and no per-dataset tuning. The per-image idea extends naturally to soft weighting that keeps SelfFence's statistics and determinism, to view-level tests for scenes in which pixel-level tests remove needed geometry, and to cross-view depth checks with per-image thresholds. Testing on more scene types, such as indoor and noisy real-world captures, would show how far one configuration transfers.

\section*{\uppercase{Acknowledgements}}
We acknowledge the support of the Natural Sciences and Engineering Research Council of Canada (NSERC) through a Discovery Grant. This research was enabled in part by support provided by Calcul Qu\'ebec (calculquebec.ca) and the Digital Research Alliance of Canada (alliancecan.ca). AI tools: Claude~\cite{anthropic2026claude} was used for editorial purposes in this manuscript. All outputs were inspected by the authors to ensure accuracy and originality.

\bibliographystyle{apalike}
{\small
\bibliography{egbib}}

\end{document}